\documentclass[10pt,twocolumn,letterpaper]{article}

\usepackage[pagenumbers]{cvpr} % arXiv version: non-anonymous, no review line numbers/header

\usepackage{cuted} %< for strip environment
\usepackage{currfile} %< for \currfilebase macro
\usepackage{caption} %< for "\captionof" commands (teaser)

\usepackage{multirow}
\usepackage{makecell}

\usepackage{pifont}

\newcommand{\lw}{LiveWorld\xspace}
\newcommand{\Plan}{\textsc{Plan}\xspace}
\newcommand{\Place}{\textsc{Place}\xspace}
\newcommand{\Prompt}{\textsc{Prompt}\xspace}
\newcommand{\vect}[1]{\mathbf{#1}}
\newcommand{\up}{$\uparrow$}
\newcommand{\down}{$\downarrow$}
\definecolor{deltablue}{RGB}{140,81,10}   % 
\newcommand{\gr}[1]{\textcolor{deltablue}{#1}}

\newcommand{\grrep}[1]{{\color{black!55}#1}}

\usepackage{tikz}
\usetikzlibrary{positioning,arrows.meta,fit,calc,backgrounds,decorations.pathreplacing,shapes.geometric}

\definecolor{bpOurs}{RGB}{0,114,178}      % our method / our new component
\definecolor{bpPrior}{RGB}{213,94,0}      % prior work, failure, cost
\definecolor{bpData}{RGB}{0,158,115}      % data, queries, inputs
\definecolor{bpAccent}{RGB}{230,159,0}    % a third role if needed
\definecolor{bpGray}{RGB}{110,110,110}    % reused / frozen / given parts, annotations
\definecolor{bpLight}{RGB}{238,238,238}   % neutral fills
\colorlet{bpOursFill}{bpOurs!18}
\colorlet{bpPriorFill}{bpPrior!15}
\colorlet{bpDataFill}{bpData!15}

\tikzset{
  bp/base/.style   ={draw=black!70, line width=0.5pt, rounded corners=2pt, align=center,
                     font=\sffamily\scriptsize, minimum height=0.6cm, inner sep=3pt},
  bp/module/.style ={bp/base, fill=white},
  bp/frozen/.style ={bp/base, fill=bpLight, draw=bpGray, text=black!80},
  bp/ours/.style   ={bp/base, fill=bpOursFill, draw=bpOurs, line width=0.7pt},
  bp/prior/.style  ={bp/base, fill=bpPriorFill, draw=bpPrior},
  bp/data/.style   ={bp/base, fill=bpDataFill, draw=bpData},
  bp/todo/.style   ={bp/base, dashed, draw=bpGray, text=bpGray},
  bp/flow/.style   ={-{Latex[length=1.6mm]}, line width=0.6pt, black!75},
  bp/note/.style   ={font=\sffamily\tiny, text=bpGray, align=center},
  bp/panel/.style  ={font=\sffamily\footnotesize\bfseries, anchor=west},
  bp/frame/.style  ={draw=black!70, fill=white, line width=0.4pt},
}

\definecolor{cvprblue}{rgb}{0.21,0.49,0.74}
\usepackage[pagebackref,breaklinks,colorlinks,allcolors=cvprblue]{hyperref}

\def\confName{CVPR}
\def\confYear{2027}

\title{World-P{$^3$}: Plan, Place, and Prompt for Entity-Consistent Video World Model}

\author{
Zaiwang Gu$^{1*}$ \qquad Yingzhi Xia$^{1*}$ \qquad Yanyu Xu$^{2}$ \qquad Jun Cheng$^{1\dagger}$\\[4pt]
{\normalsize $^{1}$IAIC, A*STAR, Singapore \qquad $^{2}$Shandong University, China}\\[2pt]
{\small $^{*}$Equal contribution \qquad $^{\dagger}$Corresponding author}
}

\begin{document}

\twocolumn[{%
  \renewcommand\twocolumn[1][]{#1}%
  \maketitle
  \begin{center}
    \centering
    \captionsetup{type=figure}
    \centering
\begin{tikzpicture}[x=1cm,y=1cm]
  \pgfmathsetlengthmacro{\cmpx}{0.5cm}                              % width of the row-label gutter
  \pgfmathsetlengthmacro{\cmpg}{0.07cm}                             % gap between images
  \pgfmathsetlengthmacro{\cmpw}{(0.85*\linewidth-\cmpx-3*\cmpg)/4}       % image width
  \pgfmathsetlengthmacro{\cmph}{0.57692*\cmpw}                     % image height (832x480 frames)
  \pgfmathsetlengthmacro{\cmpr}{\cmph+0.44cm}                       % row pitch (image + script line)
  \tikzset{cmp/tag/.style={font=\sffamily\scriptsize, text=white, inner sep=1.8pt, rounded corners=1pt, anchor=south west},
           cmp/bad/.style={cmp/tag, fill=bpPrior}, cmp/ok/.style={cmp/tag, fill=bpOurs},
           cmp/row/.style={font=\sffamily\scriptsize\bfseries, rotate=90, anchor=center},
           cmp/script/.style={font=\sffamily\scriptsize, text=black!70, anchor=north west, inner sep=0pt}}
  %% images and column heads
  \foreach \g/\name [count=\c from 0] in {lw/{\lw}, wd/{WorldDirector}, p3/{\textbf{World-P$^3$ (ours)}}, ref/{Reference (first frame)}} {
    \node[font=\sffamily\footnotesize, anchor=base, inner sep=0pt] at ({\cmpx+\c*(\cmpw+\cmpg)+0.5*\cmpw}, 0.12) {\name};
    \foreach \r in {1,2,3} {
      \node[inner sep=0pt, anchor=north west] (i\r\g) at ({\cmpx+\c*(\cmpw+\cmpg)}, {-(\r-1)*\cmpr})
        {\includegraphics[width=\cmpw]{fig/compare/r\r_\g.jpg}};
    }
  }
  %% our column is outlined in the colour of the method
  \foreach \r in {1,2,3} {\draw[bpOurs, line width=0.9pt] (i\r p3.south west) rectangle (i\r p3.north east);}
  %% row labels: the three failures named in the text
  \foreach \r/\lab in {1/{(1) Unreached target}, 2/{(2) Entity duplication}, 3/{(3) Appearance drift}} {
    \node[cmp/row] at ({0.5*\cmpx-0.04cm}, {-(\r-1)*\cmpr-0.5*\cmph}) {\lab};
  }
  %% the script step that ends at the revisit
  \node[cmp/script] at ([yshift=-2.5pt]i1lw.south west) {Script: ``The person walks toward the \textbf{weathered shed door} on the right, stops beside it, and rests a hand on the doorframe.''};
  \node[cmp/script] at ([yshift=-2.5pt]i2lw.south west) {Script: ``The person walks toward the \textbf{potted tomato plant} and leans slightly against the wicker basket beside it.''};
  \node[cmp/script] at ([yshift=-2.5pt]i3lw.south west) {Script: ``The person walks toward the \textbf{wooden crate} on the left, pauses beside it.''};
  %% verdicts of the VLM judges (majority of three) on the criterion of each row
  \node[cmp/bad] at ([shift={(2pt,2pt)}]i1lw.south west) {\ding{55} not at the shed door};
  \node[cmp/bad] at ([shift={(2pt,2pt)}]i1wd.south west) {\ding{55} not at the shed door};
  \node[cmp/ok]  at ([shift={(2pt,2pt)}]i1p3.south west) {\ding{51} at the shed door};
  \node[cmp/bad] at ([shift={(2pt,2pt)}]i2lw.south west) {\ding{55} two copies};
  \node[cmp/bad] at ([shift={(2pt,2pt)}]i2wd.south west) {\ding{55} four copies};
  \node[cmp/ok]  at ([shift={(2pt,2pt)}]i2p3.south west) {\ding{51} one entity};
  \node[cmp/bad] at ([shift={(2pt,2pt)}]i3lw.south west) {\ding{55} different person};
  \node[cmp/bad] at ([shift={(2pt,2pt)}]i3wd.south west) {\ding{55} different person};
  \node[cmp/ok]  at ([shift={(2pt,2pt)}]i3p3.south west) {\ding{51} same person};
\end{tikzpicture}
\caption{\textbf{When the camera returns, prior methods lose the script.} Qualitative revisit comparison of LiveWorld, WorldDirector, and $\text{World-P}^3$ (ours) given the same first frame (last column), event script, and camera trajectory. While baselines suffer from (1) unreached targets, (2) entity duplication, and (3) appearance drift, $\text{World-P}^3$ preserves entity count, identity, and scripted spatial placement.}
\label{fig:compare}

  \end{center}
  \vspace{0.2cm}
}]

\begin{abstract}
Video world models simulate scenes responding to camera motion and action scripts, yet maintaining entity consistency across camera revisits remains challenging. 
Recent methods use off-screen monitors to evolve 3D entity motion out of view, but still suffer from unreached targets, entity duplication, and appearance drift. 
We argue that this arises from modeling the 4D world state as an unstructured representation within unconstrained generative priors, entangling global spatial routing, identity, and local pose dynamics. 
To this end, we propose \textbf{World-P$^3$} (\textbf{P}lan, \textbf{P}lace, \textbf{P}rompt), a training-free framework that constructs a factorized 4D world state representation by decoupling entity evolution into three orthogonal dimensions. 
Specifically, \textbf{(1) Plan} grounds scripted landmarks into explicit 3D trajectories to replace unconstrained wandering and ensure target arrival. \textbf{(2) Place} locks a single entity instance to the planned path while preserving its synthesized poses and shape integrity, reducing duplication and appearance drift. \textbf{(3) Prompt} injects expected action descriptions at revisits to reduce geometric ambiguities. 
Evaluated on all 100 scenes of LiveBench across image, geometric, and three VLM-judge metrics, World-P$^3$ improves event accuracy by 22.0--35.8 points over LiveWorld and by 34.6--37.1 points over WorldDirector, while boosting landmark arrival rates from 16.8\%--22.1\% to 47.4\%--62.0\% with higher identity consistency and lower duplication.
\end{abstract}

\section{Introduction}
\label{sec:intro}

Video world models generate what a moving camera sees in a scene that responds to camera motion and multi-step action scripts~\cite{deepmind2025genie3,he2025matrixgame2,mao2025yume15,sun2025worldplay}. Beyond remembering static backgrounds~\cite{li2025vmem,wu2025spatialmemory,xiao2025worldmem,yu2025contextasmemory,zhao2025spatia}, a simulator must track \emph{out-of-sight dynamics}~\cite{duan2026liveworld,lu2026persistent,ma2026stevo}. Common video generators lack an explicit off-screen state; once an entity leaves the field of view, it either freezes in place or disappears entirely when the camera returns.

Recent methods model off-screen evolution using auxiliary video ``monitors'' lifted into 3D (LiveWorld~\cite{duan2026liveworld}) or 2D trajectory controls with appearance binding (WorldDirector~\cite{wang2026worlddirector}). However, when the camera pans away and later revisits the scene, these methods still suffer from three common issues (Fig.~\ref{fig:compare}): \textbf{(1) unreached targets}, where the entity misses the scripted landmark (LiveWorld succeeds in only 16.8\%--22.1\% of revisits); \textbf{(2) entity duplication}, often because instance matching fails and a second monitor renders the same entity again (59.4\% of LiveWorld revisits with two monitors show duplicates, against 16.8\% with one); and \textbf{(3) appearance drift},  where the returning entity no longer looks like the one in the first frame (LiveWorld keeps the same individual in only 63.1\%--68.2\% of revisits).

We argue that these failures arise from modeling the 4D world state as an unstructured representation within unconstrained generative priors, which entangles where an entity goes, who it is, and how it moves. Simply fixing one aspect is not enough: adding text prompts at revisits cannot correct where an entity goes, while simply shifting the initial entity to the destination loses natural body movements. Our key insight is to factorize the 4D world state into three orthogonal dimensions---retaining the off-screen monitor's strength in generating natural body poses, while explicitly controlling entity paths, identity, and revisit actions.

In this paper, we introduce World-P$^3$ (Plan, Place, Prompt), a training-free framework that builds a factorized 4D world state representation by decoupling entity evolution into three orthogonal dimensions. Specifically, to resolve unreached targets, \textbf{Plan} grounds scripted landmarks in 3D to replace free-form wandering with explicit paths that guide the entity to its destination. To prevent duplication and appearance drift without losing natural motion, \textbf{Place} keeps a single entity locked to its initial appearance and moves the monitor's natural body poses along the planned path, while using a Shape Hold step to repair broken 3D shapes with nearby complete frames so the entity remains whole at revisits. Finally, to clarify postures that 3D points alone cannot express, \textbf{Prompt} uses the render's foreground text channel at camera revisits to describe expected actions, ensuring the revisited entity matches the script.

Without modifying any model weights, we evaluate World-P$^3$ across 100 scenes (400 sequences, 800 camera revisits) using three independent VLM judges (Qwen3-VL~\cite{bai2025qwen3vl}, InternVL3.5~\cite{bai2025qwen3vl}, and Mistral-Small~\cite{mistralai_mistral_small_3_1_24b_instruct_2503}). Across the three judges, Landmark arrival jumps from 16.8\%--22.1\% (LiveWorld) to 47.4\%--62.0\%, identity consistency rises from 63.1\%--68.2\% to 85.9\%--92.7\%, and duplication drops from 27.0\%--28.4\% to 13.6\%--16.0\%. Overall event accuracy improves by 22.0--35.8 percentage points over LiveWorld and by 34.6--37.1 percentage point over WorldDirector. Controlled ablations show that the planned 3D targets account for the gain in landmark reaching, re-anchoring the monitor's motion restores natural articulation that a rigid copy loses, and shape hold repairs revisits whose last monitor frame is fragmented. Our contributions are summarized as follows:
\begin{itemize}
    \item \textbf{Factorized 4D World State Formulation:} We identify that off-screen revisit failures arise from modeling the 4D world state as an unstructured representation within unconstrained generative priors, and propose to factorize entity evolution into three orthogonal dimensions---global spatial routing, local pose and identity, and revisit action semantics.
    \item \textbf{Training-Free World-P$^3$ Framework:} We introduce a model-agnostic conditioning interface for evolve-and-render world models that combines explicit 3D path planning (\textbf{Plan}), identity-locked 4D placement with \textit{Shape Hold} repair (\textbf{Place}), and foreground revisit prompting (\textbf{Prompt}) without modifying network weights.
    \item \textbf{Experiment Validation:} Across 100 scenes (800 camera revisits) evaluated by three VLM judges, World-P$^3$ substantially outperforms both LiveWorld and the trained WorldDirector in event accuracy, landmark arrival, identity consistency, and deduplication, supported by controlled ablations verifying each component's role.
\end{itemize}

\def\ovvispath{(0,0.00) -- (0,1.00) -- (47,1.00) -- (48,0.98) -- (49,1.00) -- (51,0.99) -- (52,0.88) -- (53,0.81) -- (54,0.68) -- (55,0.62) -- (56,0.53) -- (57,0.47) -- (58,0.40) -- (59,0.38) -- (60,0.34) -- (61,0.24) -- (62,0.17) -- (63,0.11) -- (66,0.11) -- (67,0.17) -- (68,0.24) -- (69,0.34) -- (70,0.38) -- (71,0.40) -- (72,0.47) -- (73,0.53) -- (74,0.62) -- (75,0.68) -- (76,0.81) -- (77,0.88) -- (78,0.99) -- (80,1.00) -- (81,0.98) -- (82,1.00) -- (177,1.00) -- (178,0.98) -- (179,1.00) -- (181,0.99) -- (182,0.88) -- (183,0.81) -- (184,0.68) -- (185,0.62) -- (186,0.53) -- (187,0.47) -- (188,0.40) -- (189,0.38) -- (190,0.34) -- (191,0.24) -- (192,0.17) -- (193,0.11) -- (196,0.11) -- (197,0.17) -- (198,0.24) -- (199,0.34) -- (200,0.38) -- (201,0.40) -- (202,0.47) -- (203,0.53) -- (204,0.62) -- (205,0.68) -- (206,0.81) -- (207,0.88) -- (208,0.99) -- (210,1.00) -- (211,0.98) -- (212,1.00) -- (259,1.00) -- (259,0.00) -- cycle}

\begin{figure*}[t]
\centering
%% image card: \ovimg{x}{y}{width}{height}{file}{border colour}
\def\ovimg#1#2#3#4#5#6{%
  \begin{scope}
    \clip[rounded corners=1.5pt] (#1,#2) rectangle ++(#3,#4);
    \node[inner sep=0pt, anchor=south west] at (#1,#2) {\includegraphics[width=#3cm,height=#4cm]{fig/overview/#5}};
  \end{scope}
  \draw[ov/edge, #6] (#1,#2) rectangle ++(#3,#4);}
%% module of P3: \ovmod{x}{y}{NAME}{section label}{question = subsection title}{steps}{when}
\def\ovmod#1#2#3#4#5#6#7{%
  \fill[bpOurs!9, rounded corners=2pt] (#1,#2) rectangle ++(\ovW,\ovH);
  \begin{scope}
    \clip[rounded corners=2pt] (#1,#2) rectangle ++(\ovW,\ovH);
    \fill[bpOurs] (#1,#2+1.17) rectangle ++(\ovW,0.39);
  \end{scope}
  \draw[bpOurs, line width=0.8pt, rounded corners=2pt] (#1,#2) rectangle ++(\ovW,\ovH);
  \node[anchor=west, inner sep=0pt, text=white, font=\sffamily\bfseries\fontsize{7.5}{8}\selectfont] at (#1+0.13,#2+1.365) {#3};
  \node[anchor=east, inner sep=0pt, text=white, font=\sffamily\fontsize{6}{7}\selectfont] at (#1+\ovW-0.13,#2+1.365)
    {{\hypersetup{allcolors=white}\cref{#4}}};
  \node[anchor=west, inner sep=0pt, font=\sffamily\itshape\fontsize{5.7}{7}\selectfont, text=bpOurs!75!black] at (#1+0.13,#2+1.0) {#5};
  \node[anchor=west, ov/txt, align=left, text width=2.5cm] at (#1+0.13,#2+0.61) {#6};
  \node[anchor=west, font=\sffamily\fontsize{5.5}{6}\selectfont, text=bpOurs!80!black, draw=bpOurs!60, line width=0.3pt,
        rounded corners=1pt, inner sep=1.3pt, fill=white] at (#1+0.13,#2+0.17) {#7};}

\resizebox{\linewidth}{!}{%
\begin{tikzpicture}[x=1cm,y=1cm]
  %% ---------- grid: cell 2.7 x 1.56 (832 x 480 frames), row pitch 1.9 ----------
  \def\ovW{2.7}\def\ovH{1.56}
  \def\ovA{0}\def\ovB{3.25}\def\ovC{6.55}\def\ovD{9.85}\def\ovR{13.1}\def\ovV{14.35}   % column left edges
  \def\ovra{4.12}\def\ovrb{2.22}\def\ovrc{0.32}                                         % row bottom edges
  \tikzset{
    ov/txt/.style  ={font=\sffamily\fontsize{6}{7}\selectfont, inner sep=0pt},
    ov/lab/.style  ={ov/txt, text=black!75, anchor=north west},
    ov/chip/.style ={font=\sffamily\fontsize{5.5}{6}\selectfont, text=white, inner sep=1.1pt, rounded corners=0.8pt},
    ov/flow/.style ={-{Latex[length=1.5mm,width=1.2mm]}, line width=0.6pt, black!70},
    ov/edge/.style ={line width=0.7pt, rounded corners=1.5pt},
  }
  %% ================= column A: inputs =================
  \ovimg{\ovA}{\ovra}{\ovW}{\ovH}{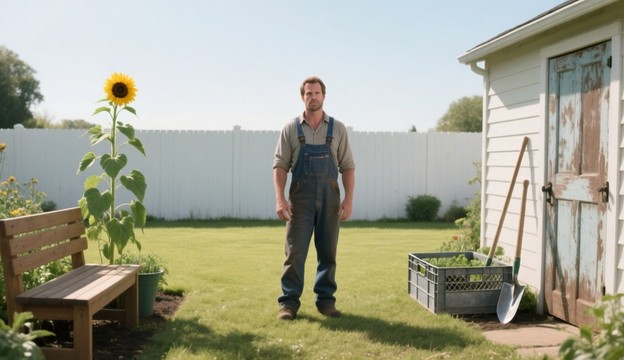}{bpData}
  \node[ov/lab] at (\ovA,\ovra-0.06) {first frame $I_0$, depth $D_0$};
  %% script: a deck of K cards, the step of this round on top
  \foreach \d in {0.12,0.06,0} {\draw[ov/edge, bpData, fill=white] (\ovA+\d,\ovrb+\d) rectangle ++(2.58,1.44);}
  \node[ov/txt, align=left, text width=2.3cm] at (\ovA+1.29,\ovrb+0.72)
    {{\bfseries\color{bpData!75!black}$s_2$}\;\,``The person walks toward {\bfseries\color{bpPrior}the weathered shed door} on the right, stops beside it, \dots''};
  \node[ov/lab] at (\ovA,\ovrb-0.06) {script $s_1,\dots,s_K$};
  %% camera trajectory, top view to scale: lateral move of 0.41, entity at depth 0.64, half field of view 29.8 deg
  \draw[ov/edge, bpData, fill=white] (\ovA,\ovrc) rectangle ++(\ovW,\ovH);
  \begin{scope}[shift={(\ovA,\ovrc)}]
    \fill[bpPrior!13] (1.138,0.42) -- (0.52,1.50) -- (1.756,1.50) -- cycle;
    \draw[bpPrior, line width=0.4pt, densely dashed] (0.52,1.50) -- (1.138,0.42) -- (1.756,1.50);
    \fill[bpData!20, opacity=0.85] (1.80,0.42) -- (1.182,1.50) -- (2.418,1.50) -- cycle;
    \draw[bpData, line width=0.4pt] (1.182,1.50) -- (1.80,0.42) -- (2.418,1.50);
    \fill[bpPrior] (1.138-0.07,0.42-0.05) rectangle ++(0.14,0.1);
    \fill[bpData!80!black] (1.80-0.07,0.42-0.05) rectangle ++(0.14,0.1);
    \draw[{Latex[length=1.1mm,width=0.9mm]}-{Latex[length=1.1mm,width=0.9mm]}, line width=0.4pt, black!70] (1.25,0.42) -- (1.69,0.42);
    \fill[black] (1.80,1.45) circle (0.045);
    \node[ov/chip, text=black!80, anchor=west] at (1.68,1.22) {entity};
    \node[ov/chip, text=bpPrior, anchor=north] at (0.95,0.33) {out of sight};
    \node[ov/chip, text=bpData!75!black, anchor=north] at (1.95,0.33) {in view};
  \end{scope}
  \node[ov/lab] at (\ovA,\ovrc-0.06) {camera trajectory (top view)};

  %% ================= row 1: Plan =================
  \ovmod{\ovB}{\ovra}{PLAN}{sec:plan}{where the entity should be}
    {landmark $\rightarrow$ SAM~3\\ + $D_0$ $\rightarrow$ 3D target $\vect{p}_k$}{before inference}
  \ovimg{\ovC}{\ovra}{\ovW}{\ovH}{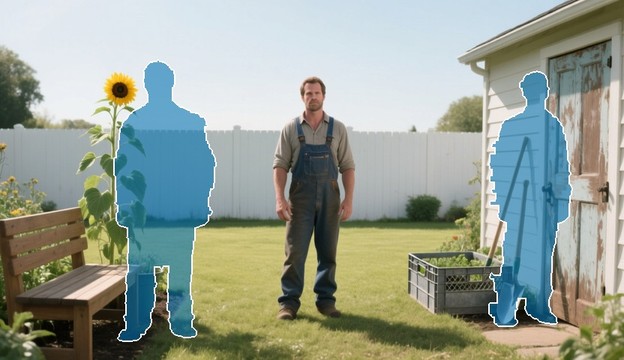}{bpOurs}
  %% first-frame entity (p_0 = e), its silhouette moved to p_1 and p_2, and the landmark centres l_1, l_2
  \draw[white, line width=0.7pt, -{Latex[length=1.2mm,width=1mm]}] (\ovC+1.17,\ovra+0.20) -- (\ovC+0.93,\ovra+0.16);
  \draw[white, line width=0.7pt, -{Latex[length=1.2mm,width=1mm]}] (\ovC+0.93,\ovra+0.09) -- (\ovC+2.10,\ovra+0.13);
  \node[ov/chip, fill=black!65] at (\ovC+1.35,\ovra+1.34) {$\vect{p}_0$};
  \node[ov/chip, fill=bpOurs] at (\ovC+0.70,\ovra+1.41) {$\vect{p}_1$};
  \node[ov/chip, fill=bpOurs] at (\ovC+2.287,\ovra+1.36) {$\vect{p}_2$};
  \foreach \x/\y/\n/\a in {0.311/0.357/1/south, 2.487/0.774/2/south} {
    \fill[bpPrior, draw=white, line width=0.4pt] (\ovC+\x,\ovra+\y) circle (0.055);
    \node[ov/chip, fill=bpPrior, anchor=\a] at (\ovC+\x,\ovra+\y+0.08) {$\vect{l}_\n$};}
  \node[ov/lab] at (\ovC,\ovra-0.06) {targets $\vect{p}_k$, landmarks $\vect{l}_k$};
  %% reference of the single registered entity, and the static scene of LiveWorld
  \ovimg{\ovD}{\ovra}{0.611}{\ovH}{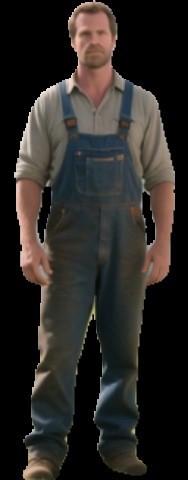}{bpOurs}
  \ovimg{\ovD+0.85}{\ovra}{1.85}{1.067}{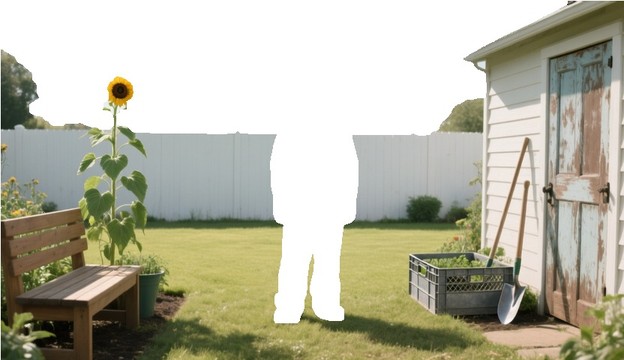}{bpGray}
  \node[ov/lab] at (\ovD,\ovra-0.06) {$I_\mathrm{ref}$};
  \node[ov/lab] at (\ovD+0.85,\ovra-0.06) {static scene $\mathcal{S}$};

  %% ================= row 2: monitor of LiveWorld -> Place =================
  \ovimg{\ovB+0.30}{\ovrb+0.175}{2.4}{1.385}{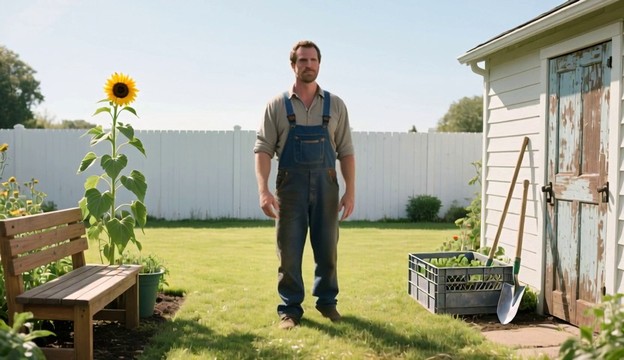}{bpGray}
  \ovimg{\ovB+0.15}{\ovrb+0.0875}{2.4}{1.385}{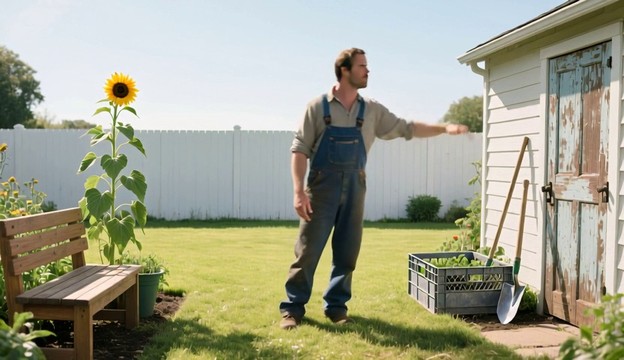}{bpGray}
  \ovimg{\ovB}{\ovrb}{2.4}{1.385}{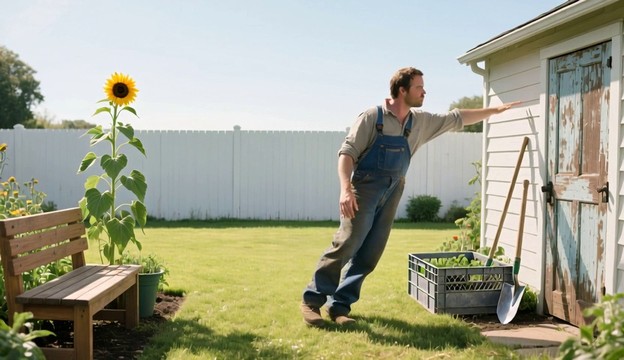}{bpGray}
  \node[ov/lab] at (\ovB,\ovrb-0.06) {monitor of \lw: video of $s_k$};
  \ovmod{\ovC}{\ovrb}{PLACE}{sec:place}{how the entity gets there}
    {shape hold $\rightarrow$ re-anchor\\ $\rightarrow$ colours of $\Gamma_E$}{every round $k$}
  \ovimg{\ovD}{\ovrb}{\ovW}{\ovH}{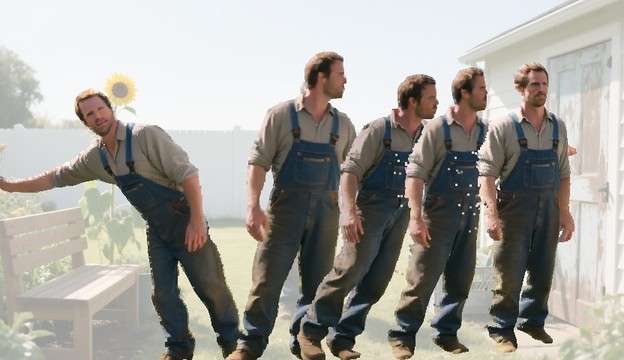}{bpOurs}
  \draw[bpOurs, line width=0.6pt, -{Latex[length=1.2mm,width=1mm]}] (\ovD+0.93,\ovrb+1.43) -- (\ovD+2.06,\ovrb+1.43)
    node[midway, ov/chip, fill=white, text=bpOurs!85!black, inner sep=0.8pt] {$\sigma_t$};
  \node[ov/chip, fill=bpOurs] at (\ovD+0.707,\ovrb+1.43) {$\vect{p}_1$};
  \node[ov/chip, fill=bpOurs] at (\ovD+2.27,\ovrb+1.43) {$\vect{p}_2$};
  \node[ov/lab] at (\ovD,\ovrb-0.06) {points $X'_t$ on the planned path};

  %% ================= row 3: Prompt =================
  \ovmod{\ovB}{\ovrc}{PROMPT}{sec:prompt}{what the entity is doing}
    {visibility $\rightarrow$ revisit rounds\\ $\rightarrow$ VLM caption $c_k$}{before inference}
  \draw[ov/edge, bpOurs, fill=white] (\ovC,\ovrc) rectangle (\ovD+\ovW,\ovrc+\ovH);
  %% revisit schedule: fraction of first-frame entity points visible in each of the 260 cameras (real values, fig/overview/vis.tex)
  \begin{scope}[shift={(\ovC+0.15,\ovrc+0.94)}, x=0.022008cm, y=0.33cm]
    \fill[bpData!22] \ovvispath;
    \fill[bpPrior!55] (61,0) rectangle (68.5,1);
    \fill[bpPrior!55] (191,0) rectangle (198.5,1);
    \draw[bpData!80!black, line width=0.35pt] (0,0) -- (259,0);
    \foreach \f in {65,130,195} {\draw[black!45, line width=0.3pt, densely dotted] (\f,0) -- (\f,1.12);}
    \foreach \f/\k in {32.5/1, 99/2, 162.5/3, 228/4} {\node[ov/chip, text=black!60] at (\f,0.42) {round \k};}
    \foreach \f/\k in {129/2,259/4} {
      \fill[bpOurs, draw=white, line width=0.3pt] (\f,1) circle (0.05cm);
      \node[ov/chip, text=bpOurs!85!black, anchor=south east] at (\f+2,1.08) {revisit: $c_\k$};}
  \end{scope}
  \node[ov/txt, anchor=north west, align=left, text width=5.7cm] at (\ovC+0.15,\ovrc+0.83)
    {{\bfseries\color{bpOurs!85!black}$c_2$}\;\,``A man in overalls stands beside the weathered shed, hand resting on the doorframe, facing the camera after walking from the bench.''};
  \node[ov/lab] at (\ovC,\ovrc-0.06) {entity visibility ({\color{bpPrior}$\blacksquare$ out of sight}); a caption $c_k$ only in revisit rounds};

  %% ================= renderer and output =================
  \draw[bpGray, fill=bpLight, line width=0.6pt, rounded corners=2pt] (\ovR,\ovrc) rectangle (\ovR+0.8,\ovra+\ovH);
  \node[rotate=90, font=\sffamily\fontsize{7.5}{8}\selectfont, text=black!80, inner sep=0pt] at (\ovR+0.4,2.9) {renderer $R$ of \lw};
  \node[font=\sffamily\fontsize{6}{7}\selectfont, text=bpGray, align=center, inner sep=0pt] at (\ovR+0.4,\ovrc+0.3) {\ding{100}\\[-1pt] frozen};
  \ovimg{\ovV}{\ovra}{\ovW}{\ovH}{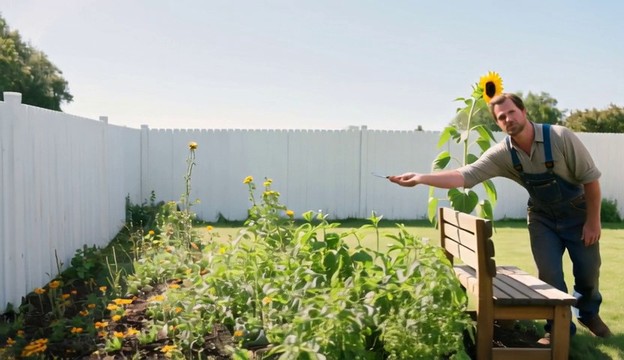}{black!55}
  \ovimg{\ovV}{\ovrb}{\ovW}{\ovH}{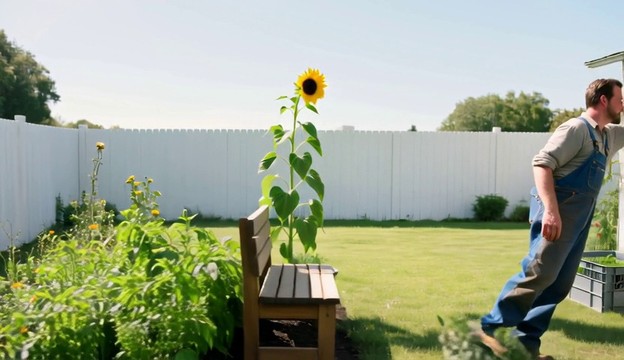}{black!55}
  \ovimg{\ovV}{\ovrc}{\ovW}{\ovH}{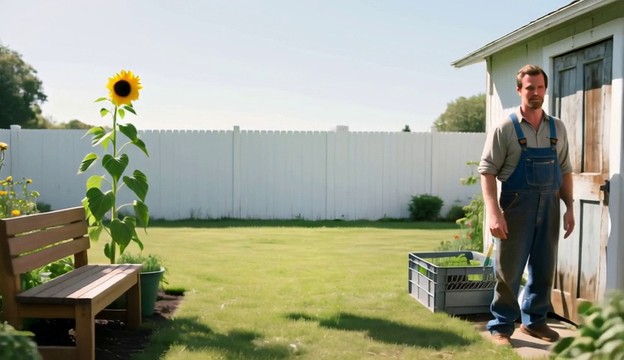}{bpOurs}
  \draw[bpOurs, line width=1.0pt, rounded corners=1.5pt] (\ovV,\ovrc) rectangle ++(\ovW,\ovH);
  \node[ov/lab] at (\ovV,\ovra-0.06) {round 2, $t{=}1$: camera away};
  \node[ov/lab] at (\ovV,\ovrb-0.06) {$t{=}33$};
  \node[ov/lab] at (\ovV,\ovrc-0.06) {$t{=}65$: revisit at the shed door};

  %% ================= arrows (all on the grid) =================
  \draw[ov/flow] (\ovA+\ovW,\ovra+0.98) -- (\ovB,\ovra+0.98);                 % I_0, D_0 -> Plan
  \draw[ov/flow] (\ovA+\ovW,\ovrb+0.78) -- (\ovB,\ovrb+0.78);                 % script -> monitor
  \fill[black!70] (2.975,\ovrb+0.78) circle (0.035);
  \draw[ov/flow] (2.975,\ovrb+0.78) |- (\ovB,\ovra+0.48);                     % script -> Plan
  \draw[ov/flow] (2.975,\ovrb+0.78) |- (\ovB,\ovrc+1.08);                     % script -> Prompt
  \draw[ov/flow] (\ovA+\ovW,\ovrc+0.58) -- (\ovB,\ovrc+0.58);                 % camera -> Prompt
  \draw[ov/flow] (\ovB+\ovW,\ovra+0.78) -- (\ovC,\ovra+0.78);                 % Plan -> targets
  \draw[ov/flow] (\ovC+\ovW,\ovra+1.18) -- (\ovD,\ovra+1.18);                 % entity segmented by Plan -> I_ref
  \draw[ov/flow] (\ovC+2.52,\ovra) -- (\ovC+2.52,\ovrb+\ovH);                 % targets -> Place
  \draw[ov/flow] (\ovB+\ovW,\ovrb+0.78) -- (\ovC,\ovrb+0.78) node[midway, above=0.5pt, ov/txt] {$X_t$};
  \draw[ov/flow] (\ovC+\ovW,\ovrb+0.78) -- (\ovD,\ovrb+0.78) node[midway, above=0.5pt, ov/txt] {$X'_t$};
  \draw[ov/flow] (\ovB+\ovW,\ovrc+0.78) -- (\ovC,\ovrc+0.78);                 % Prompt -> schedule and caption
  \draw[ov/flow] (\ovD+0.611,\ovra+1.33) -- (\ovR,\ovra+1.33);                % I_ref -> R
  \draw[ov/flow] (\ovD+\ovW,\ovra+0.53) -- (\ovR,\ovra+0.53);                 % S -> R
  \draw[ov/flow] (\ovD+\ovW,\ovrb+0.78) -- (\ovR,\ovrb+0.78);                 % X'_t -> R
  \draw[ov/flow] (\ovD+\ovW,\ovrc+0.78) -- (\ovR,\ovrc+0.78) node[midway, above=0.5pt, ov/txt] {$c_k$};
  \draw[line width=0.6pt, black!70] (\ovR+0.8,\ovrb+0.78) -- (14.125,\ovrb+0.78) (14.125,\ovrc+0.78) -- (14.125,\ovra+0.78);
  \foreach \y in {\ovra,\ovrb,\ovrc} {\draw[ov/flow] (14.125,\y+0.78) -- (\ovV,\y+0.78);}
\end{tikzpicture}}
\caption{\textbf{Overview of the World-P$^3$,} shown with real intermediate results of one round ($k=2$).
\Plan lifts the landmark $\vect{l}_k$ of each script step to a 3D target $\vect{p}_k$.
\Place keeps the bodies generated by the monitor of \lw and moves them onto the path from $\vect{p}_{k-1}$ to $\vect{p}_k$ (five of 65 frames over the faded first frame).
\Prompt finds the revisit rounds from the entity's visibility and writes their captions $c_k$.
The renderer $R$ receives these points, the static scene $\mathcal{S}$, a first-frame reference $I_\mathrm{ref}$ of the one registered entity, and the caption.
Blue is new, grey is \lw with unchanged weights, green is input.}
\label{fig:overview}
\end{figure*}

\section{Related Work}
\label{sec:related}

\paragraph{Memory in video world models.}
Interactive video world models generate frames from actions or camera poses~\cite{deepmind2025genie3,he2025matrixgame2,li2025gamecraft,mao2025yume,mao2025yume15,sun2025worldplay} and maintain revisit consistency through past-frame retrieval~\cite{xiao2025worldmem,yu2025contextasmemory}, surfel-indexed views~\cite{li2025vmem}, or spatial memory of the scene~\cite{wu2025spatialmemory,zhao2025spatia}.
Remembering past observations, however, does not by itself account for off-screen evolution. HyDRA~\cite{chen2026hydra} and ReMind~\cite{xu2026remind} extend memory to dynamic content, supporting state evolution while entities are out of view. World Observer~\cite{choi2026worldobserver} jointly generates a perspective actor view and panoramic observer views, allowing entities outside the actor view to continue evolving in the observer views.
% HyDRA~\cite{chen2026hydra}, ReMind~\cite{xu2026remind} and World Observer~\cite{choi2026worldobserver} learn dynamic memories that keep hidden subjects evolving, but they require training and expose no state that can be inspected before rendering.

\paragraph{4D world state representations.}
To track dynamic scenes over time, recent works represent the 4D world state either implicitly in multimodal latent spaces~\cite{huang2024owl1,pan2025pan} or explicitly via symbolic structures—such as abstract state graphs~\cite{venturoli2026statecraft}, world-state tables~\cite{yang2026oneira}, executable programs over 3D boxes~\cite{huang2026programmable}, multi-agent code~\cite{fang2026coder}, future keyframe predictions~\cite{miao2026stateagent}, or time-indexed event memories~\cite{wang2026atas}. Language models have also been used to generate layouts and trajectories for on-screen video synthesis~\cite{lian2023lvd,lin2023videodirectorgpt,xu2024comp4d}. Closer to pixel-level 4D simulation, LiveWorld~\cite{duan2026liveworld} lifts off-screen video monitors into evolving 3D point clouds. However, existing explicit 4D representations either rely on coarse 3D boxes that lack articulated body motion, or model the 4D state as a single unstructured representation within unconstrained generative priors—entangling spatial paths, entity identity, and local poses. In contrast, World-P$^3$ constructs a factorized 4D world state representation that decouples entity evolution into three orthogonal dimensions, applying the right control mechanism to each.

\paragraph{Planned trajectories for off-screen entities.}
WorldDirector~\cite{wang2026worlddirector} is the closest work to ours. It uses a language model to predict 3D bounding-box trajectories, projects them into color-coded 2D masks filled with past appearance crops, and fine-tunes a 14B video model to render chunks from retrieved frames. Because this plan reaches the generator in 2D image coordinates with camera poses acting only as a soft condition, the entity stays near its target only when the generator strictly follows the camera path. World-P$^3$ instead anchors both the entity and static landmarks in the same 3D scene space, so their spatial relation holds under any camera trajectory. Moreover, rather than fine-tuning a large renderer or relying on rigid 2D boxes, World-P$^3$ is training-free and transfers natural body poses from an off-screen monitor onto the planned 3D path.

\paragraph{Evaluating out-of-sight consistency.}
LiveBench~\cite{duan2026liveworld} scores revisits to an entity that performs a scripted event while the camera looks away.
STEVO-Bench~\cite{ma2026stevo} tests natural evolution under occlusion and camera motion, WRBench~\cite{lu2026persistent} finds that 23 models resume returning targets in their abandoned state, WorldMemBench~\cite{zhou2026worldmembench} covers static and dynamic memory, and Shin \etal~\cite{shin2026track} find that an append-only KV cache fails to track unobserved state beyond the training horizon.
We follow LiveBench and add judges and checks for location, identity, duplication and motion (\cref{sec:setup}).

\section{World-P$^3$: Plan, Place, Prompt}
\label{sec:method}

Our proposed \textbf{World-P$^3$} acts as a plug-and-play control layer for any video world model $R(W_t, C_t)$ that evolves a 4D scene representation and renders views from it (\cref{fig:overview}). Instead of letting an unconstrained generator model the dynamic world state $W_t$ as a single unstructured representation, we construct a \textit{factorized 4D world state representation} that separates entity evolution into three orthogonal dimensions---where the entity goes, who it is and how it moves, and what action it performs:
\begin{equation}
\begin{aligned}
W_t &= \mathcal{F}_{\text{Place}}\Big(E_{\text{mon}}(s_k),\; \mathcal{F}_{\text{Plan}}(I_0, D_0, s_k)\Big), \\
y_t &= \mathcal{F}_{\text{Prompt}}\big(s_k, \{C_{\le t}\}\big),
\end{aligned}
\label{eq:factorized_state}
\end{equation}
where $s_k$ is the $k$-th scripted action step, $I_0$ and $D_0$ are the initial image and depth, $\{C_{\le t}\}$ tracks camera visibility up to frame $t$, and $E_{\text{mon}}$ denotes the off-screen motion monitor. Specifically, \textsc{Plan} ($\mathcal{F}_{\text{Plan}}$) controls \textit{spatial routing} by locating scripted landmarks in 3D and computing explicit target paths $p_k$ before generation (Sec.~\ref{sec:plan}). \textsc{Place} ($\mathcal{F}_{\text{Place}}$) manages \textit{body motion and entity identity} by locking a single reference $I_{\text{ref}}$ to $I_0$, repairing broken 3D shapes, and moving the monitor's natural body poses along the planned path to produce aligned 3D points $\{X'_t\}_{t=1}^T$ (Sec.~\ref{sec:place}). Finally, \textsc{Prompt} ($\mathcal{F}_{\text{Prompt}}$) provides \textit{action semantics} at camera revisits, feeding expected action descriptions $y_t$ into the foreground caption channel to clarify postures that 3D points alone cannot express (Sec.~\ref{sec:prompt}). Because this factorization only modifies the input state without touching model weights, it works seamlessly across different depth estimators, segmenters, or 4D renderers without retraining.

% ==========================================
% 3.1 PLAN
% ==========================================
\subsection{\textsc{Plan: Where the Entity Should Be}}
\label{sec:plan}

Before video generation begins, \textsc{Plan} ($\mathcal{F}_{\text{Plan}}$) locates each scripted landmark in 3D space from the initial frame $I_0$ and finds a valid stopping spot beside it. Unlike previous methods~\cite{duan2026liveworld} that feed $s_k$ purely as text to an unconstrained monitor, which may cause the entity to wander off-target, \textsc{Plan} gives the entity clear 3D destinations.

\paragraph{Finding the entity and landmarks in 3D.}
To place both the entity and its destinations in the same 3D space, we start from the initial image $I_0$ and its depth map $D_0$. For each script step $s_k$, we extract the landmark description (e.g., \textit{``the weathered shed door on the right''}) and use SAM~3 to segment both the entity and the landmark in $I_0$. Using $D_0$ to map these 2D regions into 3D yields the landmark's 3D center $l_k$, as well as the entity's initial 3D point cloud $P_E$, colors $\Gamma_E$, and center $e$. Locating both in 3D avoids the perspective errors that occur when planning paths in 2D image space.

\paragraph{Computing safe stopping spots.}
Sending the entity directly to the landmark center $l_k$ would make it overlap or collide with the object. Instead, we place the stopping spot $p_k$ just outside the landmark, along the direction from the previous spot $p_{k-1}$:
\begin{equation}
    p_k = l_k + 1.1(r_k + r_E)\frac{\Pi(p_{k-1} - l_k)}{\|\Pi(p_{k-1} - l_k)\|_2},
    \label{eq:target_pos}
\end{equation}
where $p_0 = e$, $\Pi(\cdot)$ projects a 3D vector onto the horizontal floor plane ($x\text{--}z$), and $r_E, r_k$ are the horizontal radii of the entity and landmark. We keep the vertical height ($y$) fixed to the entity's starting ground level in $e$, and set $p_k = p_{k-1}$ when a step mentions no new landmark. Computed once before rendering, these fixed spots $\{p_k\}_{k=1}^K$ provide \textsc{Place} with clear, collision-free targets no matter how the camera moves.

\newcommand{\bpbody}[4]{%
  \begin{scope}[shift={(#1,#2)}, rotate=#3]
    \draw[#4] (0,0) ellipse (0.13 and 0.29);
    \draw[#4] (0,0.41) circle (0.105);
  \end{scope}}
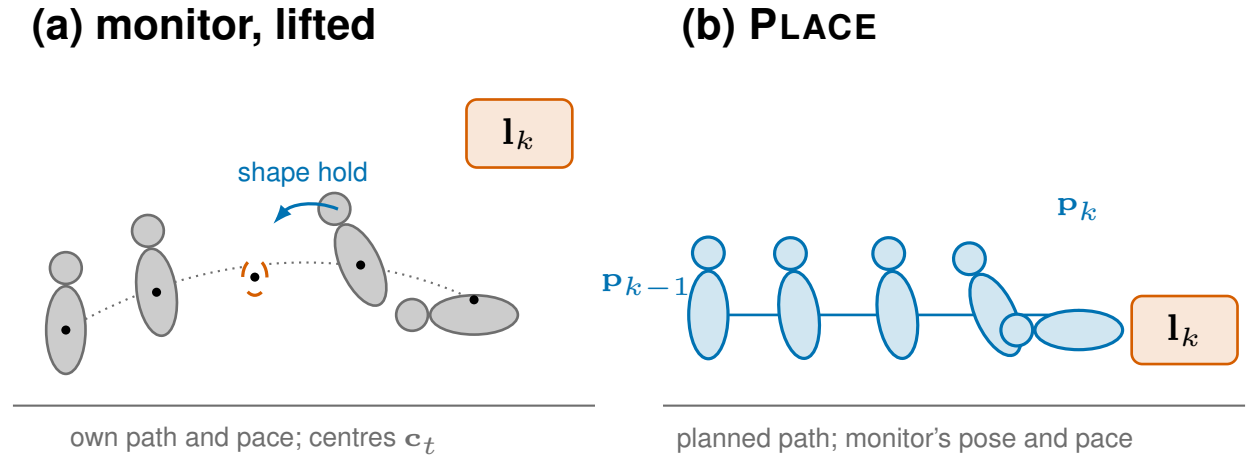
\begin{figure}[h]
\centering
\begin{tikzpicture}[x=1cm,y=1cm]
  \tikzset{bdy/.style={fill=bpGray!35, draw=bpGray, line width=0.5pt},
           bdo/.style={fill=bpOursFill, draw=bpOurs, line width=0.6pt},
           frag/.style={draw=bpPrior, dashed, line width=0.6pt, fill=white}}
  %% (a) monitor
  \begin{scope}
    \node[bp/panel] at (0,2.75) {(a) monitor, lifted};
    \draw[bpGray, line width=0.4pt] (0,0.25) -- (3.85,0.25);
    \node[bp/prior, minimum width=0.7cm, minimum height=0.45cm] at (3.35,2.05) {$\vect{l}_k$};
    \draw[densely dotted, bpGray] (0.35,0.75) .. controls (1.2,1.25) and (2.2,1.35) .. (3.05,0.95);
    \bpbody{0.35}{0.75}{0}{bdy}
    \bpbody{0.95}{1.0}{8}{bdy}
    \begin{scope}[shift={(1.6,1.15)}]
      \draw[frag] (0,-0.05) ellipse (0.08 and 0.12);
    \end{scope}
    \bpbody{2.3}{1.18}{25}{bdy}
    \bpbody{3.05}{0.85}{90}{bdy}
    \foreach \x/\y in {0.35/0.75,0.95/1.0,1.6/1.1,2.3/1.18,3.05/0.95} {\fill[black] (\x,\y) circle (0.03);}
    \draw[-{Latex[length=1.3mm]}, bpOurs, line width=0.6pt] (2.15,1.55) to[bend right=35] node[midway, above, bp/note, text=bpOurs] {shape hold} (1.72,1.45);
    \node[bp/note, align=center] at (1.6,0.02) {own path and pace; centres $\vect{c}_t$};
  \end{scope}
  %% (b) re-anchored
  \begin{scope}[xshift=4.3cm]
    \node[bp/panel] at (0,2.75) {(b) \Place };
    \draw[bpGray, line width=0.4pt] (0,0.25) -- (3.85,0.25);
    \node[bp/prior, minimum width=0.7cm, minimum height=0.45cm] at (3.45,0.75) {$\vect{l}_k$};
    \draw[bpOurs, line width=0.5pt] (0.3,0.85) -- (2.75,0.85);
    \fill[bpOurs] (0.3,0.85) circle (0.04) node[above left=-1pt, bp/note, text=bpOurs] {$\vect{p}_{k-1}$};
    \fill[bpOurs] (2.75,0.85) circle (0.04);
    \node[bp/note, text=bpOurs] at (2.75,1.55) {$\vect{p}_k$};
    \bpbody{0.3}{0.85}{0}{bdo}
    \bpbody{0.9}{0.85}{8}{bdo}
    \bpbody{1.55}{0.85}{8}{bdo}
    \bpbody{2.2}{0.85}{25}{bdo}
    \bpbody{2.75}{0.75}{90}{bdo}
    \node[bp/note, align=center] at (1.6,0.02) {planned path; monitor's pose and pace};
  \end{scope}
\end{tikzpicture}
\caption{\textbf{\Place keeps the monitor's body, not its position.}
(a) The monitor's lifted frames follow their own path and pace, unrelated to the landmark $\vect{l}_k$; a frame whose segmentation lost most of the body (dashed) borrows the nearest intact body.
(b) Each frame keeps its shape around its centre and advances along the planned path from $\vect{p}_{k-1}$ to $\vect{p}_k$ with the monitor's progress $\sigma_t$, so the entity ends beside the landmark in the monitor's final pose.}
\label{fig:placement}
\end{figure}

% ==========================================
% 3.2 PLACE
% ==========================================

\subsection{\textsc{Place: How the Entity Gets There}}
\label{sec:place}

In each round $k$, \textsc{Place} ($\mathcal{F}_{\text{Place}}$) moves the entity from $p_{k-1}$ to $p_k$ while preserving natural body motion and consistent appearance (Fig.~\ref{fig:placement}). Simply shifting the initial point cloud $P_E$ reaches $p_k$ but freezes the body into a stiff sliding motion. By contrast, raw 3D points $X_t$ ($t=1,\dots,T$) extracted from the off-screen monitor capture natural walking poses, yet suffer from off-target paths, missing body parts, and appearance changes across rounds. \textsc{Place} fixes these three issues in order: repairing broken shapes, moving the monitor's body poses onto our planned path, and locking entity identity to the initial frame $I_0$.

\paragraph{Repairing broken 3D shapes.}
When the entity turns around or moves quickly, per-frame segmentation can miss arms or legs, leading to distorted renders at revisits (Fig.~\ref{fig:placement}a, dashed silhouette). Rather than averaging across frames, we apply a \textit{shape hold} step: we flag any frame $t$ whose point count or height drops sharply below the initial entity $P_E$, and replace its centered body shape with that of the nearest intact frame. This keeps the entity's body shape whole before we move it along the path.

\paragraph{Moving body poses onto the planned path.}
Because raw monitor paths often wander off-script, we separate the entity's local body pose from its overall path. From the smoothed centers $c_t$ of the repaired point clouds, we compute the entity's relative walking progress $\sigma_t \in [0, 1]$ along the floor plane:
\begin{equation}
    \sigma_t = \frac{\sum_{\tau < t} \|\Pi(c_{\tau+1} - c_\tau)\|_2}{\sum_{\tau < T} \|\Pi(c_{\tau+1} - c_\tau)\|_2},
    \label{eq:pace}
\end{equation}
falling back to uniform time steps if the monitor barely moves. We then shift each frame's local pose $(X_t - c_t)$ onto the straight path from $p_{k-1}$ to $p_k$:
\begin{equation}
    X'_t = (X_t - c_t) + p_{k-1} + \sigma_t(p_k - p_{k-1}).
    \label{eq:reanchor}
\end{equation}
Since $\sigma_T = 1$, the resulting point clouds $\{X'_t\}_{t=1}^T$ arrive directly at $p_k$ beside landmark $l_k$ by the end of the round, keeping the monitor's natural walking rhythm without sliding (Fig.~\ref{fig:placement}b).

\paragraph{Tracking a single instance and locking color.}
To prevent duplicate entities and appearance drift across rounds, we anchor all identity cues strictly to $I_0$. Existing multi-round methods match features online (e.g., via DINOv3~\cite{simeoni2025dinov3}) and update appearance references from newly generated frames, which creates duplicate copies under large pose changes (Fig.~\ref{fig:compare}, row~2) and causes the entity's look to drift over time (Fig.~\ref{fig:compare}, row~3). Instead, \textsc{Place} applies two simple rules: (1) stopping new instance registration after $t = 0$ so only the single entity from $I_0$ is tracked; and (2) fixing $I_{\mathrm{ref}}$ to the initial entity crop while re-coloring every point in $X'_t$ using the first-frame color $\Gamma_E$ of its nearest neighbor in the centered $P_E$.

Passed to the renderer $R$ at each round, the aligned point clouds $\{X'_t\}_{t=1}^T$ and fixed reference $I_{\mathrm{ref}}$ control where and how the entity moves while locking its identity to the initial frame.

\subsection{\textsc{Prompt: What the Entity Is Doing}}
\label{sec:prompt}

\textsc{Prompt} ($\mathcal{F}_{\text{Prompt}}$) creates foreground text captions $c_k$ before rendering by detecting when the camera returns to the entity and querying a VLM (Fig.~\ref{fig:overview}, bottom). This solves two limits of relying on 3D points alone: projections of $X'_t$ fix the entity's 3D position and rough body pose, but cannot show fine details like resting a hand on a doorframe, while the renderer's foreground text channel $c_k$ is normally left empty. By filling this channel with updated action descriptions when the entity comes back into view, \textsc{Prompt} supplies the missing action details.

\paragraph{Detecting camera revisits.}
Before rendering, we check which rounds need text descriptions by tracking when the entity re-enters the camera view. Using the planned 3D path and known camera poses, we project the path onto the image plane in each frame to see if the entity is visible. Round $k$ is marked as a \textit{revisit round} only when the entity starts out of sight and returns to the frame by the end of the round (e.g., rounds 2 and 4 in Fig.~\ref{fig:overview}); all other rounds keep an empty caption $c_k = \varnothing$. We turn on captions only upon re-entry so the renderer $R$ is not told to draw the entity while it is still off-screen.

\paragraph{Generating catch-up captions.}
For each revisit round $k$, we generate an updated action description so the text matches what the entity has finished doing when the camera returns. Specifically, feeding the initial entity crop $I_{\mathrm{ref}}$ and the script steps up to that point $(s_1, \dots, s_k)$ into a VLM before rendering, we obtain a short \textit{catch-up caption} $c_k$ (e.g., $c_2$ in Fig.~\ref{fig:overview}) that describes the entity's appearance, its completed action beside landmark $l_k$, and where it walked from. We replace ongoing action text (e.g., ``walks toward...'') with $c_k$ so the prompt describes an entity that has already arrived.

Generated before rendering, $\{c_k\}_{k=1}^K$ tell $R$ what the entity is doing upon revisit, complementing the 3D points $\{X'_t\}_{t=1}^T$ that control where and how it moves.
\section{Experiments}
\label{sec:exp}

\begin{table*}[t]
\centering
\caption{Quantitative comparison of off-screen event consistency on the LiveBench dataset. We report performance across five metrics (Event, Landmark, Identity, Duplicated, and Natural motion) evaluated by three VLM judges: Qwen3-VL-8B (Q), InternVL3.5-8B (I), and Mistral-Small-3.1-24B (M). Brown rows denote paired gains of our proposed $\text{World-P}^3$ over the baselines.}
\label{tab:main}
\setlength{\tabcolsep}{3pt}
\resizebox{\linewidth}{!}{%
\begin{tabular}{l ccc ccc ccc ccc ccc}
\toprule
& \multicolumn{3}{c}{Event \up} & \multicolumn{3}{c}{Landmark \up} & \multicolumn{3}{c}{Identity \up} & \multicolumn{3}{c}{Duplicated \down} & \multicolumn{3}{c}{Natural motion \up} \\
\cmidrule(lr){2-4}\cmidrule(lr){5-7}\cmidrule(lr){8-10}\cmidrule(lr){11-13}\cmidrule(lr){14-16}
Method & Q & I & M & Q & I & M & Q & I & M & Q & I & M & Q & I & M \\
\midrule
\lw~\cite{duan2026liveworld} & 37.4 & 56.4 & 48.0 & 16.8 & 22.1 & 21.3 & 65.7 & 68.2 & 63.1 & 28.2 & 27.0 & 28.4 & \textbf{78.2} & 96.4 & \textbf{35.7} \\
WorldDirector~\cite{wang2026worlddirector} & 36.0 & 50.0 & 35.4 & 20.7 & 33.6 & 24.0 & 84.0 & 86.8 & 74.9 & 21.9 & 21.9 & 24.8 & 22.2 & 84.3 & 10.6 \\
$\text{World-P}^3$ (ours) & \textbf{73.1} & \textbf{86.0} & \textbf{70.0} & \textbf{47.4} & \textbf{62.0} & \textbf{48.8} & \textbf{92.1} & \textbf{92.7} & \textbf{85.9} & \textbf{14.5} & \textbf{13.6} & \textbf{16.0} & 72.8 & \textbf{97.4} & 32.9 \\
\midrule
\gr{$\Delta$ vs.\ \lw} & \gr{+35.8} & \gr{+29.6} & \gr{+22.0} & \gr{+30.6} & \gr{+39.9} & \gr{+27.5} & \gr{+26.8} & \gr{+24.0} & \gr{+22.6} & \gr{$-$13.8} & \gr{$-$13.4} & \gr{$-$12.4} & \gr{$-$5.4} & \gr{+1.0} & \gr{$-$2.8} \\
\gr{$\Delta$ vs.\ WorldDirector} & \gr{+37.1} & \gr{+36.0} & \gr{+34.6} & \gr{+26.7} & \gr{+28.4} & \gr{+24.7} & \gr{+8.7} & \gr{+5.9} & \gr{+11.4} & \gr{$-$7.4} & \gr{$-$8.2} & \gr{$-$8.8} & \gr{+50.6} & \gr{+13.1} & \gr{+22.2} \\
\bottomrule
\end{tabular}}
\label{tab:1}
\end{table*}

\begin{table}[t]
\centering
\caption{\textbf{Quantitative comparison across revisit types on the LiveBench dataset.} We report background fidelity ($\text{PSNR}_{\text{bg}}$, $\text{SSIM}_{\text{bg}}$, $\text{LPIPS}_{\text{bg}}$) and foreground consistency ($\text{CD}_{\text{fg}}$, $\text{DINO}_{\text{fg}}$, $\text{VQA}$) under \textit{same-pose} and \textit{new-pose} revisits. Cells show results for the first / second revisit. \grrep{Grey}: numbers reported by \lw for its full-step model on the official benchmark, whose scenes and metric code are not public; they show the scale of each metric and are not comparable with the other columns.
DINO$_\text{fg}$ penalises pose change, which favours an entity that keeps its first-frame pose. VQA-Acc uses the single-frame LiveBench question with the Qwen3-VL-8B judge.}
\label{tab:livebench}
\setlength{\tabcolsep}{2.2pt}
\resizebox{\linewidth}{!}{%
\begin{tabular}{l cccc}
\toprule
& \grrep{\lw, rep.~\cite{duan2026liveworld}} & \lw & WorldDirector & World-P$^3$ (ours) \\
\midrule
\multicolumn{5}{l}{\emph{Same-pose revisit}} \\
PSNR$_\mathrm{bg}$ \up & \grrep{20.07\,/\,19.98} & 21.23\,/\,20.05 & 12.47\,/\,13.23 & \textbf{21.47}\,/\,\textbf{20.30} \\
SSIM$_\mathrm{bg}$ \up & \grrep{0.679\,/\,0.650} & 0.763\,/\,0.730 & 0.531\,/\,0.541 & \textbf{0.767}\,/\,\textbf{0.735} \\
LPIPS$_\mathrm{bg}$ \down & \grrep{0.301\,/\,0.330} & 0.125\,/\,0.152 & 0.456\,/\,0.435 & \textbf{0.122}\,/\,\textbf{0.149} \\
CD$_\mathrm{fg}$ \down & \grrep{0.068\,/\,0.135} & 0.038\,/\,0.051 & -- & 0.072\,/\,0.077 \\
DINO$_\mathrm{fg}$ \up & \grrep{0.760\,/\,0.721} & 0.590\,/\,0.579 & \textbf{0.721}\,/\,\textbf{0.697} & 0.673\,/\,0.659 \\
VQA-Acc \up & \grrep{59.1\,/\,54.6} & 32.0\,/\,37.5 & 28.0\,/\,29.0 & \textbf{72.0}\,/\,\textbf{76.0} \\
\midrule
\multicolumn{5}{l}{\emph{New-pose revisit}} \\
DINO$_\mathrm{fg}$ \up & \grrep{0.691\,/\,0.632} & 0.503\,/\,0.541 & 0.644\,/\,0.591 & \textbf{0.650}\,/\,\textbf{0.642} \\
VQA-Acc \up & \grrep{52.8\,/\,49.5} & 31.0\,/\,46.5 & 44.0\,/\,43.0 & \textbf{69.0}\,/\,\textbf{77.0} \\
\bottomrule
\end{tabular}}
\end{table}

\subsection{Setup}
\label{sec:setup}

\paragraph{Benchmark.}
LiveBench~\cite{duan2026liveworld} evaluates camera revisits to an entity performing scripted events while out of view. Since its scenes and evaluation code are not public, we reconstruct the full 100-scene LiveBench setting using the official generation pipeline of \lw, pairing initial images from Qwen-Image~\cite{wu2025qwenimage} with event scripts from Qwen3-VL~\cite{bai2025qwen3vl}. Each scene includes four trajectories of four rounds (two same-pose and two new-pose camera paths), yielding 400 sequences, 1,600 rounds, and 800 revisits in total (72 scenes feature people and 28 feature animals). We report our main results across all 100 scenes. The PLAN and PROMPT ablations use a 30-scene development subset and the SHAPE HOLD ablation a separate 30-scene test subset, keeping sequences, configurations, and random seeds identical across all compared methods.

\paragraph{Metrics.}
We first report the standard LiveBench metrics (\cref{tab:livebench}): background PSNR, SSIM, and LPIPS on same-pose revisits; foreground similarity $\mathrm{DINO_{fg}}$~\cite{oquab2023dinov2}; foreground Chamfer distance $\mathrm{CD_{fg}}$ between the rendered entity and its conditioning points; and single-frame VQA-Acc for fair comparison.

However, single-frame VQA is noisy (agreeing with frames 10 and 20 steps earlier in only ${\sim}65\%$ of revisits) and lenient about location, while $\mathrm{DINO_{fg}}$ penalizes valid pose changes and ignores duplicate entities. We add five VLM-judged metrics. \emph{Event (3 frames)} takes a majority vote across the revisit frame and frames 10 and 20 earlier, and \emph{Landmark} uses the same three-frame vote to verify arrival beside the target landmark (excluding cases that start there). \emph{Identity} checks whether background-masked crops of the initial and revisit frames depict the same individual regardless of pose, while \emph{Duplicated} counts entity instances per frame to catch spurious copies. Finally, \emph{Natural motion} classifies an eight-frame grid of each round as \emph{natural}, \emph{gliding}, \emph{static}, or \emph{absent} to ensure that spatial and identity gains do not come from freezing the entity.

\paragraph{Baselines and implementation.}
We evaluate World-P$^3$ with \lw and WorldDirector-14B~\cite{wang2026worlddirector}. Instead of native Gemini planner of WorldDirector, we supply it with the same camera trajectories and 3D targets from \Plan (converted to 3D bounding-box trajectories) so all methods share identical destinations. We sample WorldDirector with its default 50 steps and trim its 321-frame output to the 260-frame LiveBench length. World-P$^3$ uses the frozen monitor and renderer of \lw (Wan2.1-T2V-14B step-distilled, 4 sampling steps, $480\times832$ resolution) with SAM~3~\cite{carion2025sam3} for \Plan. Each sequence is generated on a single NVIDIA H200 GPU, with all experiments parallelized across 24 H200 GPUs.

%% Whole-sequence comparison (Sec. 4.2, full width): two complete 16 s sequences, one frame every 2 s.
%% Real, unedited frames of final_video.mp4 (fig/stability/<seq>_<method>_<frame>.jpg, see fig/stability/SOURCES.md):
%%   (a) scene_070 / case1_right     (b) scene_026 / case1_left     methods: lw, wd, p3 (v1.3)
%% Columns are grouped by round (rounds 1 and 3: camera turns away; rounds 2 and 4: camera returns, revisit at the end).
%% Tags on the revisit frames are the majority verdict of the three VLM judges on the named criterion.
%% Colours as in every figure: orange = failure of prior work, blue = P3, green = input (script), grey = given (camera).
%% Needs \usepackage{pifont} (preamble.tex).
\begin{figure*}[t]
\centering
\begin{tikzpicture}[x=1cm,y=1cm]
  \pgfmathsetlengthmacro{\stx}{1.40cm}                                  % gutter for the row labels
  \pgfmathsetlengthmacro{\stg}{0.03cm}                                  % gap between frames
  \pgfmathsetlengthmacro{\stR}{0.09cm}                                  % extra gap between rounds
  \pgfmathsetlengthmacro{\stw}{(\linewidth-1.5pt-\stx-8*\stg-3*\stR)/9} % frame width (1.5pt: outline of our row)
  \pgfmathsetlengthmacro{\sth}{0.57692*\stw}                           % frame height (832x480)
  \pgfmathsetlengthmacro{\stb}{0.27cm}                                  % height of the script bar
  \pgfmathsetlengthmacro{\stB}{\stb+0.04cm+3*\sth+2*\stg+0.13cm}        % pitch of one sequence block
  \tikzset{
    st/txt/.style   ={font=\sffamily\fontsize{6}{7}\selectfont, inner sep=0pt},
    st/bar/.style   ={rounded corners=1pt, line width=0pt},
    st/tag/.style   ={font=\sffamily\fontsize{5}{6}\selectfont, text=white, inner sep=1.3pt, rounded corners=0.8pt, anchor=north west},
    st/bad/.style   ={st/tag, fill=bpPrior}, st/ok/.style={st/tag, fill=bpOurs},
    st/row/.style   ={st/txt, anchor=east, align=right},
  }
  %% x of the left edge of column c (0..8) and of the right edge
  \newcommand{\stxl}[1]{\stx+(#1)*(\stw+\stg)+(((#1)>2)+((#1)>4)+((#1)>6))*\stR}
  \newcommand{\stxr}[1]{\stx+(#1)*(\stw+\stg)+(((#1)>2)+((#1)>4)+((#1)>6))*\stR+\stw}

  %% ---- header: what the camera does in each round, and the time of every column
  \foreach \a/\b/\lab/\f in {0/2/{round 1: camera turns away from the entity}/bpLight,
                              3/4/{round 2: camera returns}/black!17,
                              5/6/{round 3: camera turns away}/bpLight,
                              7/8/{round 4: camera returns}/black!17} {
    \fill[st/bar, \f] ({\stxl{\a}}, 0.36) rectangle ({\stxr{\b}}, 0.62);
    \node[st/txt, text=black!75] at ({0.5*(\stxl{\a})+0.5*(\stxr{\b})}, 0.49) {\lab};
  }
  \node[st/row, text=black!75] at ({\stx-0.1cm}, 0.49) {Camera};
  \node[st/row, text=black!75] at ({\stx-0.1cm}, 0.165) {Time};
  \foreach \c/\t in {0/0, 1/2, 2/4, 3/6, 5/10, 6/12, 7/14} {
    \node[st/txt, text=black!65] at ({\stxl{\c}+0.5*\stw}, 0.165) {\t\,s};
  }
  \foreach \c/\t/\k in {4/8/1, 8/16/2} {
    \node[st/txt, font=\sffamily\bfseries\fontsize{6}{7}\selectfont, text=white, fill=black!72, rounded corners=1pt, inner xsep=3pt, inner ysep=1.6pt]
      at ({\stxl{\c}+0.5*\stw}, 0.165) {\t\,s: revisit \k};
  }

  %% ---- the two sequences
  \foreach \s/\sn [count=\q from 0] in {a/(a), b/(b)} {
    \pgfmathsetlengthmacro{\yo}{-\q*\stB}                               % top of this block (script bar)
    \pgfmathsetlengthmacro{\yi}{\yo-\stb-0.04cm}                        % top of the first row of frames
    \node[st/row, text=black!75] at ({\stx-0.1cm}, {\yo-0.5*\stb}) {\textbf{\sn}\; Script};
    \foreach \g/\name [count=\r from 0] in {lw/{LiveWorld}, wd/{WorldDirector}, p3/{\textbf{\color{bpOurs}World-P$^{\mathbf 3}$}\\[-1pt]\textbf{\color{bpOurs}(ours)}}} {
      \node[st/row] at ({\stx-0.1cm}, {\yi-\r*(\sth+\stg)-0.5*\sth}) {\name};
      \foreach \fr [count=\c from 0] in {000,032,064,097,129,162,194,227,259} {
        \node[inner sep=0pt, anchor=north west] (\s\g\fr) at ({\stxl{\c}}, {\yi-\r*(\sth+\stg)})
          {\includegraphics[width=\stw]{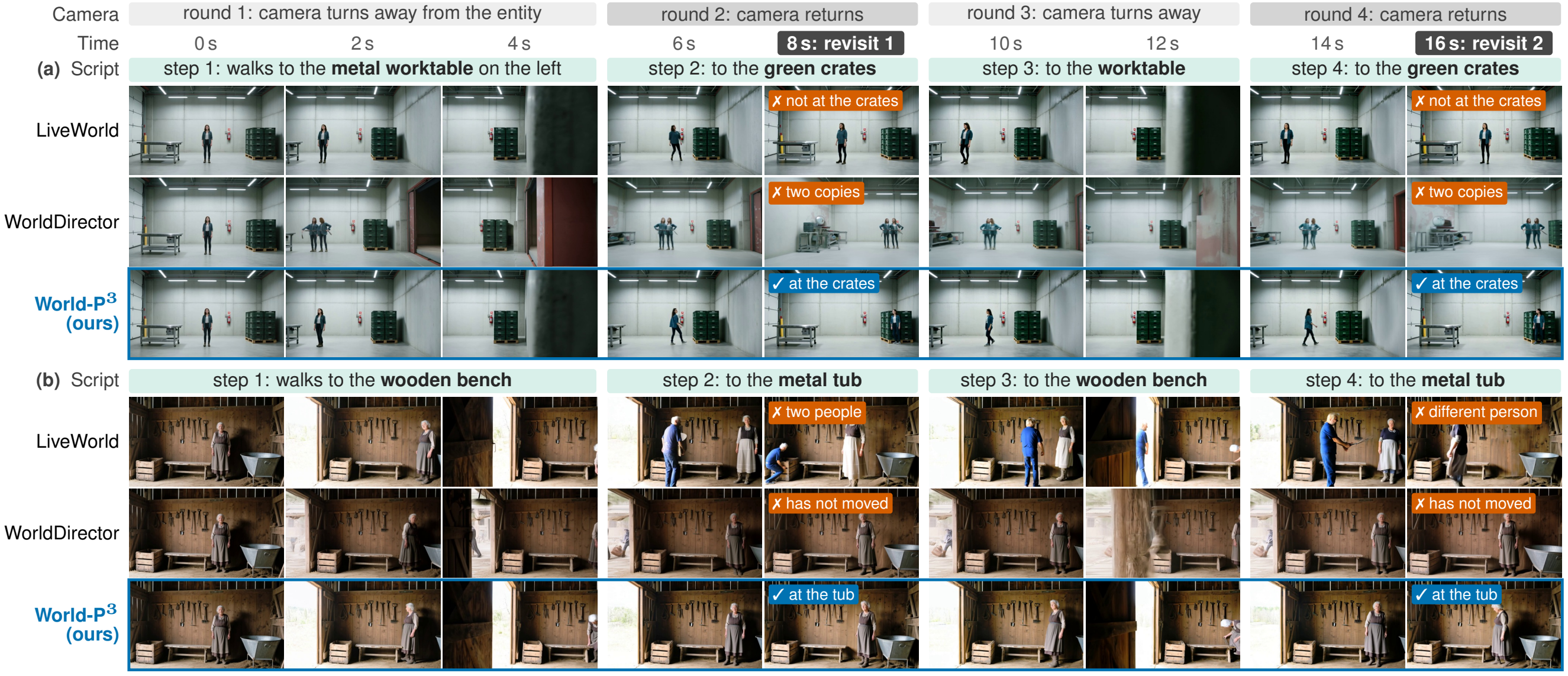}};
      }
    }
    %% our row is outlined in the colour of the method
    \draw[bpOurs, line width=0.9pt] (\s p3000.north west) rectangle (\s p3259.south east);
  }

  %% ---- script of each sequence, one step per round (green = input)
  \foreach \s/\q/\ta/\tb/\tc/\td in {
      a/0/{step 1: walks to the \textbf{metal worktable} on the left}/{step 2: to the \textbf{green crates}}/{step 3: to the \textbf{worktable}}/{step 4: to the \textbf{green crates}},
      b/1/{step 1: walks to the \textbf{wooden bench}}/{step 2: to the \textbf{metal tub}}/{step 3: to the \textbf{wooden bench}}/{step 4: to the \textbf{metal tub}}} {
    \pgfmathsetlengthmacro{\yo}{-\q*\stB}
    \foreach \a/\b/\lab in {0/2/{\ta}, 3/4/{\tb}, 5/6/{\tc}, 7/8/{\td}} {
      \fill[st/bar, bpDataFill] ({\stxl{\a}}, {\yo-\stb}) rectangle ({\stxr{\b}}, {\yo});
      \node[st/txt, text=black!85] at ({0.5*(\stxl{\a})+0.5*(\stxr{\b})}, {\yo-0.5*\stb}) {\lab};
    }
  }

  %% ---- verdicts of the VLM judges (majority of three) on the two revisit frames
  \foreach \n/\sty/\lab in {
      alw129/bad/{\ding{55} not at the crates}, alw259/bad/{\ding{55} not at the crates},
      awd129/bad/{\ding{55} two copies},        awd259/bad/{\ding{55} two copies},
      ap3129/ok/{\ding{51} at the crates},      ap3259/ok/{\ding{51} at the crates},
      blw129/bad/{\ding{55} two people},        blw259/bad/{\ding{55} different person},
      bwd129/bad/{\ding{55} has not moved},     bwd259/bad/{\ding{55} has not moved},
      bp3129/ok/{\ding{51} at the tub},         bp3259/ok/{\ding{51} at the tub}} {
    \node[st/\sty] at ([shift={(1.3pt,-1.3pt)}]\n.north west) {\lab};
  }
\end{tikzpicture}
\caption{\textbf{World-P$^3$ stays on script from the first frame to the last.}
Two complete 16\,s sequences, one frame every 2\,s; all methods share the first frame, the script and the camera trajectory.
(a)~\lw returns between the landmarks at both revisits, and WorldDirector shows the person twice from the first seconds on.
(b)~\lw spawns a second person and returns with a different one; WorldDirector never lets the woman leave for the bench.
World-P$^3$ keeps one entity with its first-frame appearance, beside the scripted landmark at both revisits.
Tags: majority verdict of three VLM judges ({\color{bpPrior}orange}: fail, {\color{bpOurs}blue}: pass).}
\label{fig:qual}
\end{figure*}

\subsection{Main results}
\label{sec:main}

\Cref{tab:main} compares World-P$^3$ against \lw and WorldDirector across all 100 scenes on spatial execution, identity persistence, and motion naturalness. On spatial execution, World-P$^3$ achieves 70.0\%--86.0\% event accuracy, improving by 22.0--35.8 points over \lw (37.4\%--56.4\%) and by 34.6--37.1 points over WorldDirector (35.4\%--50.0\%), while raising landmark arrival rates to 47.4\%--62.0\% compared with 16.8\%--22.1\% for \lw and 20.7\%--33.6\% for WorldDirector. On identity persistence, World-P$^3$ reaches 85.9\%--92.7\% identity consistency (+22.6--26.8 points over \lw and +5.9--11.4 points over WorldDirector) and lowers entity duplication to 13.6\%--16.0\% (down by 12.4--13.8 points from \lw and 7.4--8.8 points from WorldDirector). On natural motion, World-P$^3$ scores 72.8\%, 97.4\%, and 32.9\% across the three judges, remaining comparable to \lw ($-5.4$, $+1.0$, and $-2.8$ points) while outperforming WorldDirector by 13.1--50.6 points. Overall, World-P$^3$ leads on every spatial and identity metric under all three judges, while natural-motion ratings stay within 5.4 points of LiveWorld. \Cref{fig:qual} follows two complete sequences: the failures of the baselines build up over the sequence, whereas World-P$^3$ keeps one entity beside the scripted landmark at both revisits.

\Cref{tab:livebench} reports standard LiveBench fidelity metrics across same-pose and new-pose revisits at both the first and second revisit rounds. 
Under same-pose revisits, World-P$^3$ preserves the static background $\mathcal{S}$ with PSNR of 21.47/20.30\,dB (matching \lw and avoiding WorldDirector's 12--13\,dB camera drift) while doubling single-frame VQA accuracy from 32.0\%/37.5\% to 72.0\%/76.0\%. Under new-pose revisits, although WorldDirector achieves slightly higher same-pose $\mathrm{DINO_{fg}}$ by freezing the subject, World-P$^3$ leads across both rounds in $\mathrm{DINO_{fg}}$ (0.650/0.642) and VQA accuracy (69.0\%/77.0\% vs.\ 31.0\%/46.5\% for \lw). Overall, \cref{tab:livebench} confirms that World-P$^3$ keeps the background of LiveWorld while its event accuracy holds for both revisit types and both revisits.

\subsection{Ablations}
\label{sec:ablation}

\begin{table*}[t]
\centering
\caption{\textbf{Ablation study of $\text{World-P}^3$ components on LiveBench.} We evaluate the contribution of each module under the three VLM judges (Q / I / M) as in Tab.~\ref{tab:1}: (a) target planning strategies on 30 development scenes, (b) entity placement and deformation on all 100 scenes, and (c) shape-hold mechanism on 30 test scenes across fragment and non-fragment revisits. Grey rows are references and bold marks the best.}
\label{tab:ablation}
\small
\renewcommand{\arraystretch}{1.05}

% ==================== Top Row: (a) Left & (c) Right ====================
\begin{minipage}[t]{0.51\textwidth}
\centering
\textbf{(a) Where the targets come from} \textit{(30 dev scenes, no caption)}\\[3pt]
\setlength{\tabcolsep}{0pt}
\begin{tabular*}{\linewidth}{@{\extracolsep{\fill}}l ccc ccc@{}}
\toprule
& \multicolumn{3}{c}{Event $\uparrow$} & \multicolumn{3}{c}{Landmark $\uparrow$} \\
\cmidrule{2-4} \cmidrule{5-7}
Target & Q & I & M & Q & I & M \\
\midrule
\textcolor{gray}{\lw (monitor)} & \textcolor{gray}{34.6} & \textcolor{gray}{52.1} & \textcolor{gray}{55.4} & \textcolor{gray}{11.8} & \textcolor{gray}{17.2} & \textcolor{gray}{16.2} \\
Random direction & 27.9 & 37.5 & 40.8 & 13.2 & 20.6 & 10.8 \\
Landmark of another step & 19.6 & 37.1 & 38.3 & 9.0 & 16.2 & 9.8 \\
\textbf{Planned} & \textbf{51.2} & \textbf{65.0} & \textbf{47.9} & \textbf{40.1} & \textbf{67.2} & \textbf{45.1} \\
\bottomrule
\end{tabular*}
\end{minipage}%
\hfill
\begin{minipage}[t]{0.46\textwidth}
\centering
\textbf{(c) Shape hold} \textit{(Landmark $\uparrow$, 30 test scenes)}\\[3pt]
\setlength{\tabcolsep}{0pt}
\renewcommand{\arraystretch}{1.38}
\begin{tabular*}{\linewidth}{@{\extracolsep{\fill}}l ccc ccc@{}}
\toprule
& \multicolumn{3}{c}{Fragment revisits $\uparrow$} & \multicolumn{3}{c}{Other revisits $\uparrow$} \\
\cmidrule{2-4} \cmidrule{5-7}
Variant & Q & I & M & Q & I & M \\
\midrule
No shape hold & 25.0 & 12.5 & 25.0 & 45.3 & 57.1 & 54.7 \\
\textbf{Shape hold (World-P$^3$)} & \textbf{75.0} & \textbf{75.0} & \textbf{75.0} & 44.8 & 57.7 & 55.7 \\
\bottomrule
\end{tabular*}
\end{minipage}

\vspace{8pt}

% ==================== Bottom Row: (b) Full Width ====================
\begin{minipage}{\textwidth}
\centering
\textbf{(b) How the entity moves} \textit{(100 scenes, with caption)}\\[3pt]
\setlength{\tabcolsep}{0pt}
\begin{tabular*}{\linewidth}{@{\extracolsep{\fill}}l c ccc ccc ccc ccc@{}}
\toprule
& & \multicolumn{3}{c}{Natural motion $\uparrow$} & \multicolumn{3}{c}{Event, 3 frames $\uparrow$} & \multicolumn{3}{c}{Landmark $\uparrow$} & \multicolumn{3}{c}{Identity $\uparrow$} \\
\cmidrule{3-5} \cmidrule{6-8} \cmidrule{9-11} \cmidrule{12-14}
Placement & Deform.\ $\uparrow$ & Q & I & M & Q & I & M & Q & I & M & Q & I & M \\
\midrule
\textcolor{gray}{\lw (monitor)} & \textcolor{gray}{0.378} & \textcolor{gray}{78.2} & \textcolor{gray}{96.4} & \textcolor{gray}{35.7} & \textcolor{gray}{35.4} & \textcolor{gray}{57.6} & \textcolor{gray}{47.5} & \textcolor{gray}{16.8} & \textcolor{gray}{22.1} & \textcolor{gray}{21.3} & \textcolor{gray}{65.7} & \textcolor{gray}{68.2} & \textcolor{gray}{63.1} \\
Rigid copy of $P_E$ & 0.185 & 22.6 & 86.2 & 9.9 & 58.6 & 72.6 & 56.8 & \textbf{49.2} & \textbf{71.4} & \textbf{51.5} & \textbf{93.4} & \textbf{94.4} & \textbf{89.6} \\
\textbf{Re-anchored + shape hold (World-P$^3$)} & \textbf{0.296} & \textbf{72.8} & \textbf{97.4} & \textbf{32.9} & \textbf{67.0} & \textbf{82.0} & \textbf{65.8} & 47.4 & 62.0 & 48.8 & 92.1 & 92.7 & 85.9 \\
\bottomrule
\end{tabular*}
\end{minipage}

\end{table*}

In \cref{tab:ablation}, we ablate the key components of World-P$^3$: target planning (\cref{tab:ablation}a), non-rigid motion placement (\cref{tab:ablation}b), shape hold (\cref{tab:ablation}c), and caption (Tab.~\ref{tab:caption}).

\paragraph{Targets.}
We first verify that spatial accuracy stems from our planned 3D coordinates rather than merely supplying an explicit target input (\cref{tab:ablation}a). Under identical rigid-copy placement without captions, planned targets reach the scripted landmark in 40.1\%, 67.2\%, and 45.1\% of revisits and raise event accuracy to 51.2\% and 65.0\% under Qwen and InternVL (vs.\ 34.6\% and 52.1\% for LiveWorld); Mistral rejects the rigid copy as frozen (47.9\% vs.\ 55.4\%), which re-anchoring resolves. By contrast, replacing planned coordinates with random directions or landmarks from other script steps (with the same step length) drops landmark arrival to 9.0\%--20.6\%, near the level of \lw (11.8\%--17.2\%), and lowers event accuracy across all judges. These results confirm that accurate 3D destinations are essential for script-following navigation.

\paragraph{Placement.}
Second, we compare our re-anchored monitor motion against rigid translation of $P_E$ across all 100 scenes to evaluate body articulation (\cref{tab:ablation}b). To quantify articulation without VLM bias, we also compute \emph{mask deformation} (Deform.), defined as the average $1-\mathrm{IoU}$ between consecutive bounding-box-normalized entity masks, which scores near zero for a rigidly sliding subject. LiveWorld’s unconstrained monitor achieves the highest deformation (0.378) but reaches the landmark in only 16.8\%–22.1\% of revisits; re-anchoring preserves most of this articulation while stopping at the planned target. Compared with rigid copying, re-anchoring raises Deform.\ from 0.185 to 0.296 and boosts natural-motion ratings across all judges (from 22.6\% to 72.8\% under Qwen, 86.2\% to 97.4\% under InternVL, and 9.9\% to 32.9\% under Mistral). Because many scripted events require completing a target posture beside a landmark, this restored articulation raises three-frame event accuracy by 8.4--9.4 points, while landmark arrival and identity consistency remain within 1.8--9.4 points and 1.3--3.7 points of the rigid copy, respectively. Re-anchoring thus recovers natural body motion and improves event completion at little cost in location under Qwen and Mistral and in identity under all three judges.

\paragraph{Shape hold.}
Third, we evaluate how repairing fragmented point clouds prevents distorted renders upon camera revisit (\cref{tab:ablation}c). On the 30 test scenes, 11.5\% of rounds end with a broken monitor frame; on revisits following these fragmented rounds, shape hold boosts landmark arrival from 12.5\%--25.0\% to 75.0\% across all three judges, while leaving intact rounds virtually unchanged (44.8\%--57.7\% vs.\ 45.3\%--57.1\%). Across all test revisits, single-frame event accuracy rises by 6.2 points under Qwen and $\mathrm{CD_{fg}}$ improves from 0.084 to 0.078, without affecting natural motion or identity consistency. 

% \paragraph{Caption.}
% Finally, we test what catch-up captions add when 3D geometry already places the entity. Added to the raw \lw monitor, captions raise event accuracy by 7.9 to 9.2 points while changing landmark reaching by only 1.4 to 4.9 points. On top of planned geometry, captions help most on steps ending in a posture or action, boosting three-frame event accuracy by 11.0 to 18.9 points compared with 5.3 to 10.6 points on pure walking steps. On our 14 earliest development scenes, a placebo caption naming only the entity (\textit{``The dog is in the scene.''}) adds 0.9 points of event accuracy to \lw versus 8.9 points for our catch-up caption. Catch-up captions thus supply fine-grained action states that 3D points alone cannot express.

\begin{table}[t]
\centering
\caption{\textbf{Ablation study of the catch-up caption on LiveBench.}
Results across the three VLM judges (Q\,/\,I\,/\,M); brown rows denote the gains from adding the caption to the LiveWorld monitor and to the planned geometry.}
\label{tab:caption}
\setlength{\tabcolsep}{3pt}
\resizebox{\linewidth}{!}{%
\begin{tabular}{l c ccc ccc}
\toprule
& & \multicolumn{3}{c}{Event $\uparrow$} & \multicolumn{3}{c}{Landmark $\uparrow$} \\
\cmidrule(lr){3-5}\cmidrule(lr){6-8}
State & Caption & Q & I & M & Q & I & M \\
\midrule
LiveWorld (monitor) & & 34.6 & 52.1 & 55.4 & 11.8 & 17.2 & 16.2 \\
LiveWorld (monitor) & \checkmark & 43.8 & 61.3 & 63.3 & 13.2 & 22.1 & 18.1 \\
\gr{$\Delta$ caption} & & \gr{+9.2} & \gr{+9.2} & \gr{+7.9} & \gr{+1.4} & \gr{+4.9} & \gr{+1.9} \\
\midrule
Planned geometry & & 51.2 & 65.0 & 47.9 & 40.1 & 67.2 & 45.1 \\
Planned geometry & \checkmark & 63.3 & 69.6 & 62.5 & 48.6 & 71.1 & 49.5 \\
\gr{$\Delta$ caption} & & \gr{+12.1} & \gr{+4.6} & \gr{+14.6} & \gr{+8.5} & \gr{+3.9} & \gr{+4.4} \\
\bottomrule
\end{tabular}}
\end{table}

\paragraph{Caption.}
Finally, we test what the catch-up caption adds once 3D geometry already places the entity (\cref{tab:caption}).
Added to the unmodified LiveWorld monitor, it raises event accuracy by 7.9 to 9.2 points but changes landmark reaching by only 1.4 to 4.9 points, so it conveys what the entity is doing rather than where it is.
On top of the planned geometry, it helps most on steps that end in a posture or an action, raising three-frame event accuracy by 11.0 to 18.9 points, against 5.3 to 10.6 points on steps that only move the entity (supplementary material).

\subsection{Analysis and Discussion}
\label{sec:analysis}

\paragraph{Judge reliability and bias check.}
We examine intra-judge stability and cross-judge agreement to check that our conclusions do not depend on a single judge or on a judge related to the caption writer. 
Off-screen event evaluations are hard for VLM judges: pairwise Cohen's $\kappa$ ranges from 0.28 to 0.56 for events and from 0.50 to 0.61 for landmarks, so we report all three.
% On the development revisits, a single judge repeats the same verdict across the revisit frame and frames 10 and 20 earlier in only ${\sim}65\%$ of cases, which motivates our three-frame majority vote over single-frame scoring. Pairwise agreement across the three judges is also moderate (Cohen's $\kappa$ of 0.28--0.56 for events and 0.50--0.61 for landmarks), which is why we report all three judges rather than one. 
Notably, World-P$^3$ gains over LiveWorld also hold under Mistral-Small-3.1, which is unrelated to the Qwen3-VL caption writer. 

\paragraph{Training and inference cost.}
We compare the computational overhead of World-P$^3$ against \lw across the 30 scenes to evaluate practical efficiency. 
World-P$^3$ trains nothing and adds only per-frame point operations. Each scene (four sequences on one H200, including model loading) takes a median of 126 minutes against 147 for LiveWorld, excluding the one-off PLAN and PROMPT pass.
% World-P$^3$ requires zero training or fine-tuning, executes \textsc{Plan} and \textsc{Prompt} once prior to video synthesis, and introduces only lightweight per-frame point operations during inference. Generating a full scene (four sequences on a single NVIDIA H200 GPU, including model loading) takes a median of 126 minutes with World-P$^3$ compared with 147 minutes for LiveWorld, excluding the one-off PLAN and PROMPT pass. World-P$^3$ adds no training and no rendering overhead.

\subsection{Limitations}
\label{sec:limitations}
The frozen renderer $R$ follows articulated points less tightly than a rigid copy (CD$_\text{fg}$ 0.072 vs.\ 0.050 at first same-pose revisits).
In-view mask deformation stays below that of LiveWorld (0.296 vs.\ 0.378), and under the Qwen judge 5.4 points fewer rounds are judged natural, mainly because the planned path is often shorter than the monitor's own walk, so the entity reaches its target early and stands; adapting the monitor's gait to the planned path is left to future work. A renderer aligned more closely with placed bodies would improve both landmark reaching and articulation. In addition, \Plan fixes the target height to the entity's initial ground level and tracks one primary subject per sequence, so interactions involving height changes (e.g., sitting down on a bench), non-locomotion state changes (e.g., melting), or multiple interacting entities remain beyond the current planner. Finally, our rebuilt LiveBench uses \lw's few-step renderer and its off-screen intervals are short (medians of 0.72\,s and 2.19\,s for same-pose and new-pose revisits).
\section{Conclusion}
\label{sec:conclusion}

World-P$^3$ keeps the off-screen events of a frozen video world model on script by decoupling global state control from local motion synthesis: \Plan grounds scripted destinations in the 3D scene, \Place transfers the monitor's articulated motion and pace onto the planned path while locking single-instance identity and repairing fragmented silhouettes, and \Prompt supplies explicit action semantics when the camera returns. 
Because targets and captions are determined prior to inference from known inputs, the off-screen plan can be inspected and edited before any frame is rendered, reducing unreached landmarks, entity duplication, and appearance drift without weight tuning.
Extending this framework to multiple interacting entities and non-locomotion state transitions is a natural next step.
\section{LLM Usage Statement}
\label{sec:LLM_state}
In the research, we used Claude Code to assist with implementing and debugging code. In the writing, we used Claude and Gemini to polish and revise the text and to refine the visual style of the figures and tables. The authors verified all AI-assisted content and take full responsibility for the paper.
{
    \small
    \bibliographystyle{ieeenat_fullname}
    \bibliography{main}
}

\end{document}